\documentclass[sigconf]{acmart}

\usepackage[dvipsnames]{xcolor}
\usepackage[most]{tcolorbox}
\usepackage{dirtytalk}
\usepackage{pifont}

\AtBeginDocument{%
  }

\setcopyright{acmlicensed}
\copyrightyear{2018}
\acmYear{2027}
\acmDOI{XXXXXXX.XXXXXXX}
\acmConference[WSDM '27]{Decision Making for Modern Information
Retrieval System }{February 15--19,
  2027}{Hongkong}
\acmISBN{978-1-4503-XXXX-X/2018/06}

\begin{document}

\title{Challenges and Solutions: Scaling LLM-Native Generative Retrieval to Large-scale In-Feed Recommendations}

\author{Wenhan Gao, Sourabh Kulkarni, Shubhanshu Mishra, Wenjun Zhao, Alvin Chen, Jiarui Feng, Xiyuan Wang, Wenyu Wang, Luoshu Wang, Yao Wu, Zheng Wu, Nazanin Khosravani, Li Yu, Ke Pan, Haomin Yu, Chenglin Wei, Tao Jia, Dongqi Fu, Jerry Fu, Sri Reddy, Hong Li}
\affiliation{
\institution{Meta}
\city{Menlo Park, CA}
\country{US}
}
\renewcommand{\shortauthors}{Gao et al.}

\begin{abstract}
Recent successes of large language models (LLMs) and reasoning models have inspired LLM-native generative retrieval, leveraging their language and reasoning capabilities. Such a model first tokenizes items and users as semantic IDs (SIDs), grounds them in language, then learns the recommendation system itself: what items and users are, and why they interact. As the backbone remains a LLM, it can also emit a rationale before the SIDs it recommends. Reasoning recommendation models have therefore attracted attention. We report on this approach for large-scale In-Feed Recommendations (IFR), describing three challenges and solutions. First, inference-time reasoning narrows exploration: a single rationale conditions the entire beam and collapses retrieval diversity, costly on IFR where user interests are highly diffuse. We show reasoning data retains its meaning when used as recommendation foundation rather than emitted at inference. Second, because the model is trained on logged sequences, serving reproduces the training data's temporal distribution, biasing toward old items for returning users with older histories. We solve this by conditioning SID generation on a recency token, guiding the model toward current items. Third, the SID corpus is not fixed. New items arrive continuously, leaving a trained model biased toward SIDs seen in training and weak on new items; we address this with incremental training via rolling-window masked sequence updates.
\end{abstract}


\maketitle

\noindent \textbf{Organization Portrait}: Meta builds technologies that help people connect with friends and family, find communities, and grow their businesses, operating a family of apps used by around 3.6 billion people each day. Meta develops the systems that deliver personalized recommendations across its platforms, helping people discover the content, products, and communities relevant to them.

\noindent \textbf{Presenter Biography}: Wenhan Gao is a research scientist at Meta. His current work focuses on building large-scale ranking models and leveraging large language models (LLMs) for recommendation systems. Previously, he was a staff research scientist intern at Visa Research, where he built multi-agent systems for agentic commerce. He received his Ph.D. in applied mathematics from Stony Brook University, where his research centered on AI for scientific problems. His work has been published in leading AI and science domain venues, including first-authored papers at ICML, NeurIPS, ICLR, TMLR, ACL, and JCP.

\noindent \textbf{Primary Theme}: Theme 1

\vspace{-9pt}
\section{Introduction}
Recent successes of large language models (LLMs) have driven growing interest in LLM-native recommendation, on the premise that their language and reasoning capacities transfer to recommendation: the model can be taught what an item is, who a user is, and why the two interact, grounded in natural language rather than in interaction correlations alone, as in traditional recommenders. A pioneering work, OneRec-Think~\cite{OneRec_think_kuaishou}, unifies generative retrieval and chain-of-thought reasoning in a single end-to-end model. This addresses a limitation of existing generative recommenders: implicit, black-box predictors lacking interpretable and controllable reasoning pathways. At a high level, such models take a pre-trained LLM backbone and teach it recommendation: \ding{172}items and users are tokenized into semantic IDs, multi-token sequences identifying posts or user clusters; \ding{173}these new tokens are grounded in natural language, connecting them to its semantic space; \ding{174}the model is trained on collaborative signals and interaction histories to learn real interactions with semantic understanding. The model can then be post-trained to specialize in generative retrieval and, since the backbone remains a language model, to reason about a user before generating recommendations. We report on such a system for In-Feed Recommendations (IFR). The premise is attractive, but applying it to a large-scale industrial platform poses several challenges. We organize this presentation around the three challenges and solutions.


\vspace{-6pt}
\section{Reasoning as Recommendation Foundation}
One of the attractive strengths of a pretrained-LLM backbone is that it can reason before it recommends (inference-time reasoning). On IFR data, however, we find this ineffective, despite rationales that are fluent and plausible. The cause is structural. Retrieval returns a set of K items by constrained beam search, aiming to cover a user's broad concurrent interests. Without inference-time reasoning, the model learns the marginal distribution of user interests from large-scale data. Conditioned on a rationale, generation is instead steered toward the items that fit this rationale. 
\begin{figure}[t]
\centering
\vspace{-3pt}
 \includegraphics[width=0.85\linewidth]{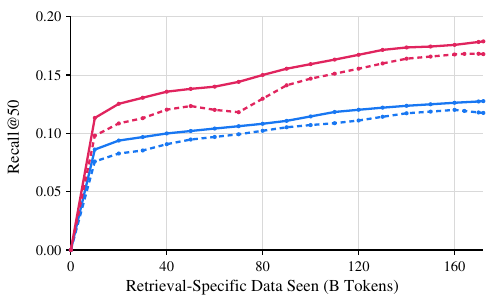}
  \vspace{-15pt}
  \caption{Next-item Recall@50 across model and data scales: Gemma-4B (red) vs. Gemma-1B (blue), trained with (solid) and without (dashed) recommendation foundation.}\label{fig:reasoning_foundation_results}
   \vspace{-17pt}
\Description{Recall vs. retrieval-specific data seen}
\end{figure}

Takeaway: generative retrieval aims to identify broad user interests, i.e., to learn the marginal distribution of the next item. Inference-time reasoning could steer the distribution to items fitting the reasoning narrative, sacrificing diversity. Although inference-time reasoning might hurt, we find that explicit reasoning data serves well as foundational knowledge: we first train the model on rationales for why two posts are co-engaged, and, for each user, on a sample of recent interactions paired with rationales for why that user engaged with those items. Fig.~\ref{fig:reasoning_foundation_results} demonstrates the importance of recommendation foundation.

\vspace{-6pt}
\section{Recency Conditioned Generation}
LLM-native recommenders trained on logged sequences inherit the temporal distribution of their training data. Consider a training user whose engagements $v_1 \dots v_5$ all occurred a week ago. At serving time, a user returning after a week of absence presents $v_1 \dots v_4$; the model is likely to emit $v_5$, now a week old. The item is plausible, but the recommendation is stale: nothing tells the model how much time has passed since those engagements, or that the corpus has moved on. This is deficient because users are far more likely to consume fresh content in IFR. We therefore make time explicit in the token stream. Each engagement is annotated with its age relative to the previous engagement, discretized into buckets and emitted alongside the item. Then, we condition generation on e.g. \say{\textit{<REC\_2h>}} for a user whose last engagement is two hours before serving. The model can then distinguish a user continuing an active session from one returning after a week, learning fresh engagements followed by fresh items.

Takeway: At inference, conditioning on a recency token steers generation toward current items rather than items contemporaneous with its training data. Table~\ref{tab:recency} presents the improvement.

\begin{table}[t]
  \caption{Recall@400 (\%) over all items in the hour after the training cutoff on all viewers and stale-history viewers (most recent engagement at least 3 days ago; ~3\% of eval population)}
  \label{tab:recency}
  \vspace{-8pt}
\resizebox{\columnwidth}{!}{
\begin{tabular}{l r r r r r r}
\toprule
& \multicolumn{3}{c}{All viewers} & \multicolumn{3}{c}{Stale history viewers} \\
\cmidrule(lr){2-4} \cmidrule(lr){5-7}
Event & No Recency & Recency & $\Delta$ &  No Recency & Recency & $\Delta$ \\
\midrule
Photo like & 17.78 & \textbf{19.83} & $+2.05$ & 3.69 & \textbf{16.12} & $+12.43$ \\
Video like & 28.66 & \textbf{30.69} & $+2.03$ & 17.94 & \textbf{26.74} & $+8.80$ \\
\bottomrule
\end{tabular}}
\vspace{-16pt}
\end{table}

\vspace{-6pt}
\section{Rolling-window Masked Sequence Updates}
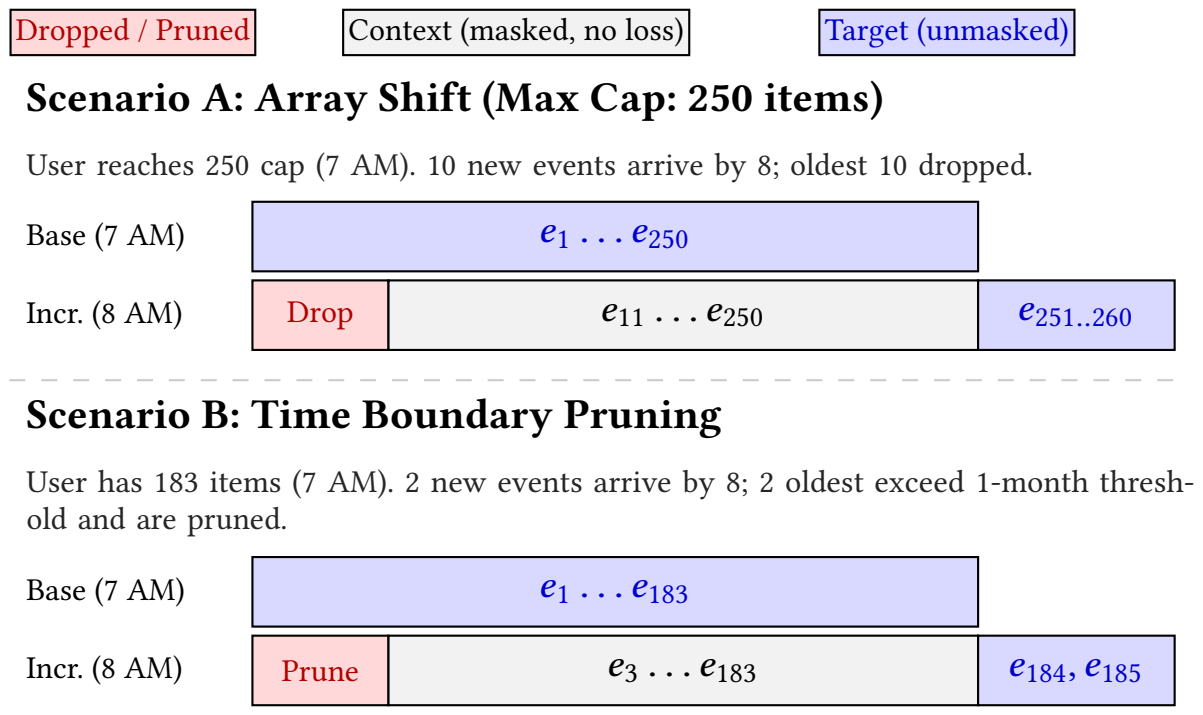
\begin{figure}[h]
  \centering
    \vspace{-5pt}
  \begin{tikzpicture}[
    font=\footnotesize,
    desc/.style={align=left, text width=7.7cm, font=\scriptsize, text=black!85},
    box/.style={draw, minimum height=0.46cm, inner sep=1pt, align=center},
    dropped/.style={box, fill=red!15, text=red!70!black},
    context/.style={box, fill=gray!10},
    target/.style={box, fill=blue!15, text=blue!80!black}
]

\node[dropped, anchor=west, minimum height=0.30cm] at (0.0, 4.60) {\scriptsize Dropped / Pruned};
\node[context, anchor=west, minimum height=0.30cm] at (2.2, 4.60) {\scriptsize Context (masked, no loss)};
\node[target, anchor=west, minimum height=0.30cm]  at (5.35, 4.60) {\scriptsize Target (unmasked)};

\node[anchor=west, font=\bfseries\small] at (0, 4.15) {Scenario A: Array Shift (Max Cap: 250 items)};
\node[desc, anchor=north west] at (0, 3.92) {
  User reaches 250 cap (7 AM). 10 new events arrive by 8; oldest 10 dropped.
};

\node[anchor=west, font=\scriptsize] at (0, 3.25) {Base (7 AM)};
\node[target, anchor=west, minimum width=4.8cm] at (1.6, 3.25) {$e_1 \dots e_{250}$};

\node[anchor=west, font=\scriptsize] at (0, 2.73) {Incr. (8 AM)};
\node[dropped, anchor=west, minimum width=0.9cm] at (1.6, 2.73) {\scriptsize Drop};
\node[context, anchor=west, minimum width=3.9cm] at (2.5, 2.73) {$e_{11} \dots e_{250}$};
\node[target, anchor=west, minimum width=1.3cm]  at (6.4, 2.73) {$e_{251..260}$};

\draw[dashed, gray!40] (0, 2.30) -- (7.7, 2.30);

\node[anchor=west, font=\bfseries\small] at (0, 2.05) {Scenario B: Time Boundary Pruning};
\node[desc, anchor=north west] at (0, 1.82) {
  User has 183 items (7 AM). 2 new events arrive by 8; 2 oldest exceed 1-month threshold and are pruned.
};

\node[anchor=west, font=\scriptsize] at (0, 0.90) {Base (7 AM)};
\node[target, anchor=west, minimum width=4.8cm] at (1.6, 0.90) {$e_1 \dots e_{183}$};

\node[anchor=west, font=\scriptsize] at (0, 0.38) {Incr. (8 AM)};
\node[dropped, anchor=west, minimum width=0.9cm] at (1.6, 0.38) {\scriptsize Prune};
\node[context, anchor=west, minimum width=3.9cm] at (2.5, 0.38) {$e_3 \dots e_{183}$};
\node[target, anchor=west, minimum width=1.3cm]  at (6.4, 0.38) {$e_{184}, e_{185}$};

\end{tikzpicture}
  \vspace{-9pt}
  \caption{R-MSU with hourly recurring training and 250 max token count as an example.}
  \vspace{-11pt}
  \label{fig:scenarios}
\end{figure}

Despite their semantic understanding, we find trained models are biased toward generating SID tuples seen in training — just as a general-purpose LLM learns from training which token combinations form valid English words and grammar. For IFR data, however, the SID corpus is not fixed: new items arrive continuously, and a generative retriever will not emit SID tuples it has never decoded. With our model, Recall@50 on the next item after the training cutoff is 11.06\% on seen SID tuples but 0.59\% on unseen ones; on the public Amazon review dataset, OneRec drops from 16.27\% to 1.28\% Recall@10 between seen and unseen tuples as well. We therefore need to refresh the model often, but training from scratch is computationally infeasible, so we refresh incrementally on a rolling-window basis, e.g. hourly. Naively, one obtains the new user sequences and trains on all of them; most of each sequence is unchanged between updates, however, so the same prefix is re-learned every round, over-emphasizing stale interactions and introducing bias. Rolling-window Masked Sequence Updates (R-MSU) has two ingredients. A rolling window rebuilds each history at the new time anchor under the training bounds (engagement age and maximum history length). A masked sequence update then passes the full sequence through the model, so new events are predicted with complete attention context, while loss is computed only on engagements arriving after the previous anchor. Each event thus contributes to the loss exactly once, as if trained from scratch, and the retained prefix serves purely as context; Figure~\ref{fig:scenarios} illustrates the mechanism.

Takeaway: A LLM retriever does badly on items whose SID tuples it has never seen in training, so the model must be refreshed as the corpus grows, but refreshing it naively is not straightforward. Masking the loss to the newly arrived events makes each event train exactly once not matter how many rounds the model is incrementally trained: naive incremental training reaches only 22.34\% photo like Recall@400, while R-MSU reaches 28.77\% on under 1/20 of the fresh data, comparable to full training on all of it (30.69\%).

\vspace{-8pt}

\bibliographystyle{ACM-Reference-Format}
\bibliography{sample-base}


\end{document}